\documentclass{egpubl}
\usepackage{eg2027}
 
\ConferenceSubmission   

\usepackage[T1]{fontenc}
\usepackage{dfadobe}  

\usepackage{cite}  
\BibtexOrBiblatex
\electronicVersion
\PrintedOrElectronic
\usepackage{amsmath}
\usepackage{amsfonts}
\usepackage{booktabs}
\usepackage{tikz}
\usepackage{animate}
\usepackage{fontawesome5}
\usetikzlibrary{arrows.meta, positioning, decorations.pathreplacing, backgrounds, calc}
\ifpdf \pdfcompresslevel=9
\else \usepackage[dvips]{graphicx} \fi

\usepackage{egweblnk}

\makeatletter
\def\ps@titlepage{\let\@mkboth\@gobbletwo
  \let\@oddhead\@empty \let\@evenhead\@empty
  \let\@oddfoot\@empty \let\@evenfoot\@empty
  \let\sectionmark=\EmptySectionmark
  \let\subsectionmark=\EmptySubsectionmark}
\def\@oddfoot{}
\def\@evenfoot{}
\makeatother
\AtBeginDocument{\hypersetup{pdfsubject={}}}

\title[ShaderArt]%
      {ShaderArt: Image-Conditioned Shader Code Generation with Vision-Language Models}

\author[L. Gabay \& M. Werman]
{Leeyam Gabay and Michael Werman\\
School of Computer Science, The Hebrew University of Jerusalem, Israel}

\begin{document}

\teaser{
\centering
\animategraphics[
    autoplay,
    loop,
    width=0.99\linewidth
]{8}{Figures/banner}{1}{8}
\caption{ShaderArt generates GLSL shader code that visually reproduces a
target input image, for both static compositions (left) and dynamic,
animated compositions (right), unlike general-purpose VLMs such as GPT,
which produce syntactically valid but visually incorrect code. Representative
excerpts of the generated GLSL are shown below each example; the complete,
unedited generated code for both examples is provided in Appendix D of the
supplementary material. Playable in Adobe Acrobat/Reader;
viewers without JavaScript support display only the first frame.}
\label{fig:teaser}
}

\maketitle
\begin{abstract}
   Vision-language models can now translate an image directly into working code, from UI mockups to vector graphics, but one visual domain resists this progress: shaders, the small GPU programs that compute per-pixel color. We show that state-of-the-art models, including GPT and Gemini, generate compiling shader code that bears little visual resemblance to the target image, even for simple gradient-filled compositions. This failure persists because nothing in these models' training ever exposes them to how their code actually renders; standard supervision optimizes code as text, never as a function of its visual output. We introduce ShaderArt, a vision-language model trained to close this gap. Starting from Qwen2.5-VL-7B, we apply LoRA fine-tuning followed by reinforcement learning via Group Relative Policy Optimization (GRPO), using a render-and-compare CLIP reward that gives the model direct visual feedback unavailable through text-only supervision. Within each GRPO group, we find that restricting the policy gradient to only the highest- and lowest-scoring completions, neutralizing the less informative middle, improves training more than reinforcement learning alone. To support this work, we release ShadeSet, the first dataset built for image-conditioned shader generation, pairing 180,000 procedurally generated OpenGL Shading Language (GLSL) shaders with their rendered output across static and animated compositions. On ShadeSet's test shaders, ShaderArt reduces CLIP distance by 61.1\% and pixel-wise L1 distance by 30.7\% relative to GPT-5.5, our strongest zero-shot commercial baseline, with even larger gains on animated shaders. These results indicate that visual grounding, not code fluency, is the primary bottleneck separating current VLMs from genuinely image-conditioned shader authoring.


\end{abstract}  
\section{Introduction}
Shaders --- small programs that run on the GPU to compute the color of
each pixel on screen --- are a fundamental building block of modern visual
computing, from real-time rendering in games to procedural content
generation and creative-coding communities such as Shadertoy. Even simple
procedural gradient and shape shaders are increasingly common as compact,
resolution-independent animated backgrounds and visual elements on
production websites, supported by a growing ecosystem of tools and
libraries for authoring and embedding them. Authoring a shader that
produces a desired visual result, however, requires reasoning
simultaneously about low-level GLSL constructs and their emergent visual
appearance, a mapping that is rarely intuitive even for experienced
practitioners. This motivates a natural goal: specifying the desired
appearance directly, for instance through a reference image, and having a
system generate the corresponding shader code automatically. Beyond
lowering the barrier to shader authoring, the resulting code is a compact,
human-readable representation of a visual style whose explicit, named
parameters expose shape, color, and motion for further editing.

Modern vision-language models (VLMs) make this goal plausible: they
generate syntactically correct code across many languages and have shown
promising results on related image-to-code tasks such as converting images
into SVG markup. It is therefore natural to ask whether they can be applied
directly to shader generation, treating a reference image as the
specification and the shader code as the program to synthesize.

Despite this promise, we find that current VLMs perform poorly when tasked with reproducing a target image as shader code. We evaluate this directly by prompting several state-of-the-art models, including GPT, and Gemini, to "de-render" images from our dataset into GLSL, and observe that performance degrades sharply as visual complexity increases: simple single-shape compositions are occasionally reproduced correctly, while scenes containing only a few additional shapes are handled poorly across all models tested. Performance also varies substantially between models, with GPT producing the most visually faithful results in our evaluation (Section~\ref{sec:main-results}), though none approach reliable accuracy. In many cases, the generated code is syntactically valid and executes without error, yet bears little visual resemblance to the input image, suggesting that these models struggle to ground their code generation in the specific visual target rather than in generic, plausible-looking shader patterns. To our knowledge, this failure mode has not been directly studied in prior work, in part because no dedicated dataset exists for evaluating image-conditioned generation of simple, static GLSL shaders.

This gap likely stems from a mismatch between what these models have learned and what the task actually requires. VLMs appear to have learned the syntax and common idioms of GLSL well enough to generate plausible shader code, but they lack an understanding of how that code maps to a specific rendered image, since standard training objectives optimize code as text rather than as a function of its visual output. Even setting aside this training mismatch, the task itself is inherently difficult: producing code that visually imitates a given image requires the model to work backward from a target appearance to the correct combination of primitives, distance functions, and blending operations that reproduce it, a compositional and numerical reasoning process quite different from the syntactic pattern-matching that typical code-generation tasks reward. This also distinguishes shaders from vector formats such as SVG, where VLM-based generation has progressed further: SVG is declarative, with each element corresponding directly to a visible shape, whereas a shader is an imperative per-pixel function in which shapes exist only implicitly as distance fields and occlusion is determined by the order of blending operations. For animated shaders, motion is additionally encoded as functions of time that must be inferred from rendered frames alone. Compounding both issues is a fundamental optimization obstacle: unlike syntax or functional correctness, visual similarity to a target image cannot be evaluated at the token level, and standard training via cross-entropy on code tokens provides no direct
signal about how well the resulting image matches the input, since the
pipeline from generated code to rendered image involves discrete token
sampling and shader compilation, neither of which is differentiable. Bridging this gap therefore requires both a way to directly supervise models on the correctness of their rendered output rather than their code alone, and a dataset that isolates this specific failure mode.

We address this gap with ShaderArt, a family of vision-language models
trained specifically to generate shader code that visually reproduces a
given input, covering both static images and short animations. Each model
is trained in two stages. We first apply low-rank adaptation (LoRA) \cite{hu2021lora} to
both the vision encoder and the language model of Qwen2.5-VL-7B,
fine-tuning it on paired image-shader examples to establish a baseline
capability for image-conditioned shader generation. We then refine the
model using Group Relative Policy Optimization (GRPO), a reinforcement
learning stage in which the model's generated code is rendered and
evaluated by its CLIP similarity to the target, providing a direct visual
supervision signal that is otherwise unavailable through standard
token-level training. Within each group of sampled completions, we retain
only the highest- and lowest-scoring candidates and neutralize the
gradient contribution of the remaining, less-informative samples, a
restriction that we find yields more effective and stable training than
using the full group. Together, these two stages allow ShaderArt to move
beyond generating merely plausible shader code and instead learn to
generate code that closely reproduces its input.

To support this task, we introduce \textsc{ShadeSet} (Section~\ref{sec:shadeset}), a procedurally generated dataset of GLSL shaders paired with their rendered output. \textsc{ShadeSet} consists of two parallel subsets, static and dynamic, each comprising 90,000 examples independently split into 81,000 training and 9,000 test samples, for 180,000 examples in total. The static subset pairs each shader with a single rendered image and covers compositions of one to three shapes, varying in scale, rotation, position, and edge smoothness, with solid or gradient fills of two or four colors whose position, rotation, and smoothness are likewise randomized, alongside a similarly parameterized background. The dynamic subset extends this setting to motion, allowing shapes to translate, rotate about their own center or an arbitrary point in space, and scale over time, with each shader represented by its code together with eight rendered frames sampled over the animation. Both subsets deliberately exclude complex lighting, three-dimensional geometry, and noise-based textures, focusing instead on a well-defined space of simple procedural compositions for which visual correctness can be assessed reliably. Its shape and gradient functions were deliberately chosen to be familiar to general-purpose VLMs (their base implementations were themselves generated with GPT), so that baseline failures cannot be attributed to unfamiliar primitives. To our knowledge, \textsc{ShadeSet} is the first dataset explicitly designed for image-conditioned generation of simple GLSL shaders, and we use its static test split to evaluate the de-rendering performance of existing VLMs reported above.

In summary, this paper makes the following contributions:
\begin{itemize} 
\item We present ShaderArt, a vision-language model fine-tuned to generate GLSL shader code that visually reproduces a given input image, addressing a failure mode we identify in existing general-purpose VLMs.
\item We introduce a GRPO-based training procedure with a render-and-compare reward derived from CLIP similarity, in which only the highest- and lowest-scoring candidates within each sampled group contribute to the gradient, improving training effectiveness over using the full group.
\item We introduce a static-to-dynamic prior-shader cascade, in which the static model's prediction for the first frame conditions the dynamic model, substantially improving both visual fidelity and compilation rate on animated shaders.
\item We construct and release \textsc{ShadeSet}, a procedurally generated
dataset of 180{,}000 paired shader-image examples (90{,}000 static and
90{,}000 dynamic), the first dataset explicitly designed for
image-conditioned generation of simple GLSL shaders.
\item We show that ShaderArt improves de-rendering performance over GPT,
our strongest commercial baseline, by 61.1\% (static) and 66.2\% (dynamic)
in CLIP distance, and by 30.7\% (static) and 47.1\% (dynamic) in L1
distance, with even larger margins over Gemini.
\end{itemize}

\section{Related Work}
\label{sec:related}

\textbf{Procedural Shader and Texture Generation.} Procedural generation of shaders and textures has a long history in computer graphics \cite{lagae2010state, perlin1985image}. More recently, machine-learning approaches have been proposed to estimate the parameters of a procedural shader or material model from a target image, fitting a fixed, pre-defined procedural graph to reproduce the appearance of the input \cite{guo2020bayesian, shi2020match, 10.1145/3355089.3356516, 10.1007/s00371-025-04096-0}, including via reinforcement learning to improve parameter prediction \cite{li2024procedural}. Closest to our setting, VLMaterial \cite{li2025vlmaterial} fine-tunes a vision-language model to generate procedural material \emph{programs}, rather than parameters for a fixed graph, from a target image, though for Blender material graphs rather than GLSL shaders, and using supervised fine-tuning alone, without feedback from rendered output. Unlike this line of work, we do not assume a fixed procedural template whose parameters are optimized to match a target; instead, we generate the executable shader code itself directly from the input image, allowing the model to determine both the structure and parameters of the shader without a predefined graph. Differentiable shader methods \cite{belhe2025automatic} similarly optimize the parameters of a given shader program by gradient descent, handling the discontinuities that make shaders difficult to differentiate; we instead generate the program itself.

\textbf{Image-to-Code Generation.} Generating structured code from visual input has been explored in adjacent domains, including converting UI mockups or screenshots into HTML/CSS \cite{si2025design2code, beltramelli2018pix2code}, and converting raster images into vector graphics such as SVG \cite{yun2026vector, rodriguez2025starvector, zhang2026duetsvg, wang2026reliable}. These works demonstrate that vision-language models can produce structured, executable representations of a visual target, motivating our investigation of whether similar capabilities extend to shader code, a domain requiring different visual primitives (procedural math, gradients, distance fields) rather than discrete markup elements. Closest to our training procedure, RLRF \cite{rodriguez2026rendering} refines an SVG-generating VLM with reinforcement learning from rendering feedback. We do not claim render-feedback reinforcement learning itself as new; rather, we apply it to shader code, where shapes are defined only implicitly by per-pixel functions and, for animated shaders, motion must be inferred as functions of time, whereas RLRF addresses static vector images.

\textbf{LLMs and VLMs for Code Generation.} Large language models have shown strong general-purpose code generation capabilities \cite{chen2021evaluating, li2022competition}, and vision-language models extend this capability to multimodal, image-conditioned settings. We build on Qwen2.5-VL \cite{bai2025qwen25vltechnicalreport}, an open-source VLM backbone, and evaluate against general-purpose commercial VLMs including GPT, Claude, and Gemini. To our knowledge, no prior work has specifically studied these models'
ability to generate GLSL shader code conditioned on a target image,
though VLMaterial \cite{li2025vlmaterial} studies the closely related
problem of generating procedural material programs from images. Our work
is also related to visual program induction, which infers programs that
reproduce a target image or shape from primitives and operations,
including hand-drawn sketches converted to graphics programs
\cite{ellis2018learning} and CSG programs inferred from 2D and 3D shapes
via reinforcement learning \cite{sharma2018csgnet}.

\textbf{Reinforcement Learning for Language Model Fine-tuning.} Group Relative Policy Optimization (GRPO) was introduced by Shao et al. as part of DeepSeekMath \cite{shao2024deepseekmath}, and later used in DeepSeek-R1 to improve reasoning capabilities without a learned value function \cite{guo2025deepseek}. We adopt GRPO as our reinforcement learning stage, using it to optimize a visual similarity reward that cannot otherwise be expressed as a differentiable training signal. Concurrent work on GRPO for diffusion-based visual generation, BranchGRPO \cite{li2026branchgrpo}, restructures rollouts into a branching tree and prunes low-value branches to reduce computation. Our edge-selection mechanism, developed independently, operates differently: it leaves sampling unchanged and modifies only the advantage computation, for autoregressive code generation. Rather than discarding intermediate-reward completions, we retain them in the training batch with their reward set to the mean of the kept completions, yielding an advantage of exactly zero so that they continue to contribute to the KL term without affecting the policy gradient.

\textbf{CLIP as a Reward Signal \cite{radford2021learning}.} CLIP similarity has been widely used as an evaluation and training signal for aligning generated visual content with a target, including in text-to-image generation \cite{fan2023dpok, zhang2024aligning}, CLIP-guided image synthesis or editing \cite{patashnik2021styleclip}, and sketch abstraction \cite{vinker2022clipasso}. Beyond its use as a training signal, CLIP-based similarity has also been shown to correlate strongly with human judgment, both in reference-free evaluation of generated captions \cite{hessel2021clipscore} and, more broadly, across perceptual tasks that require predicting how humans assess an image \cite{zalcher2025don}. This makes CLIP similarity a reasonable proxy for human-perceived visual correspondence, which motivates our use of it as the reward signal for aligning ShaderArt's rendered output with a target image. We adopt a similar principle, using CLIP similarity between a rendered shader output and its target image as the reward signal for our GRPO training stage. VLMs have also been used directly as judges that rate generated images \cite{luo2025dual}; in preliminary experiments, however, general-purpose VLMs (Claude, GPT, Gemini, and Qwen) did not reliably distinguish between near-identical renders or provide stable numeric scores, so we use CLIP similarity instead.

\textbf{Datasets for Shader Code.} Large collections of GLSL shader code exist, most notably the Shadertoy community \cite{jeremias2014shadertoy} and the Shaders-21k dataset derived from it \cite{baradad2022procedural}, which renders these programs to produce training images for visual representation learning. In principle, rendering such programs yields image--code pairs; in practice, few of them are valid targets for image-conditioned generation. Many depend on runtime, non-visual inputs such as mouse position, audio, external textures (\texttt{iChannel}), or auxiliary buffers, none of which can be recovered from a target image or reproduced by a model that outputs a single self-contained shader; many are also framerate- or time-dependent in ways not recoverable from a fixed, short sequence of frames. After filtering out such shaders, too few remain to train on. Moreover, these collections offer no control over compositional complexity, making it difficult to isolate and measure the failure mode we study \cite{eppel2026scitextures}. To our knowledge, no dataset has been specifically constructed for evaluating or training models on this task, which motivates our introduction of \textsc{ShadeSet}.

\section{Method}
\label{sec:method}

\begin{figure}[t]
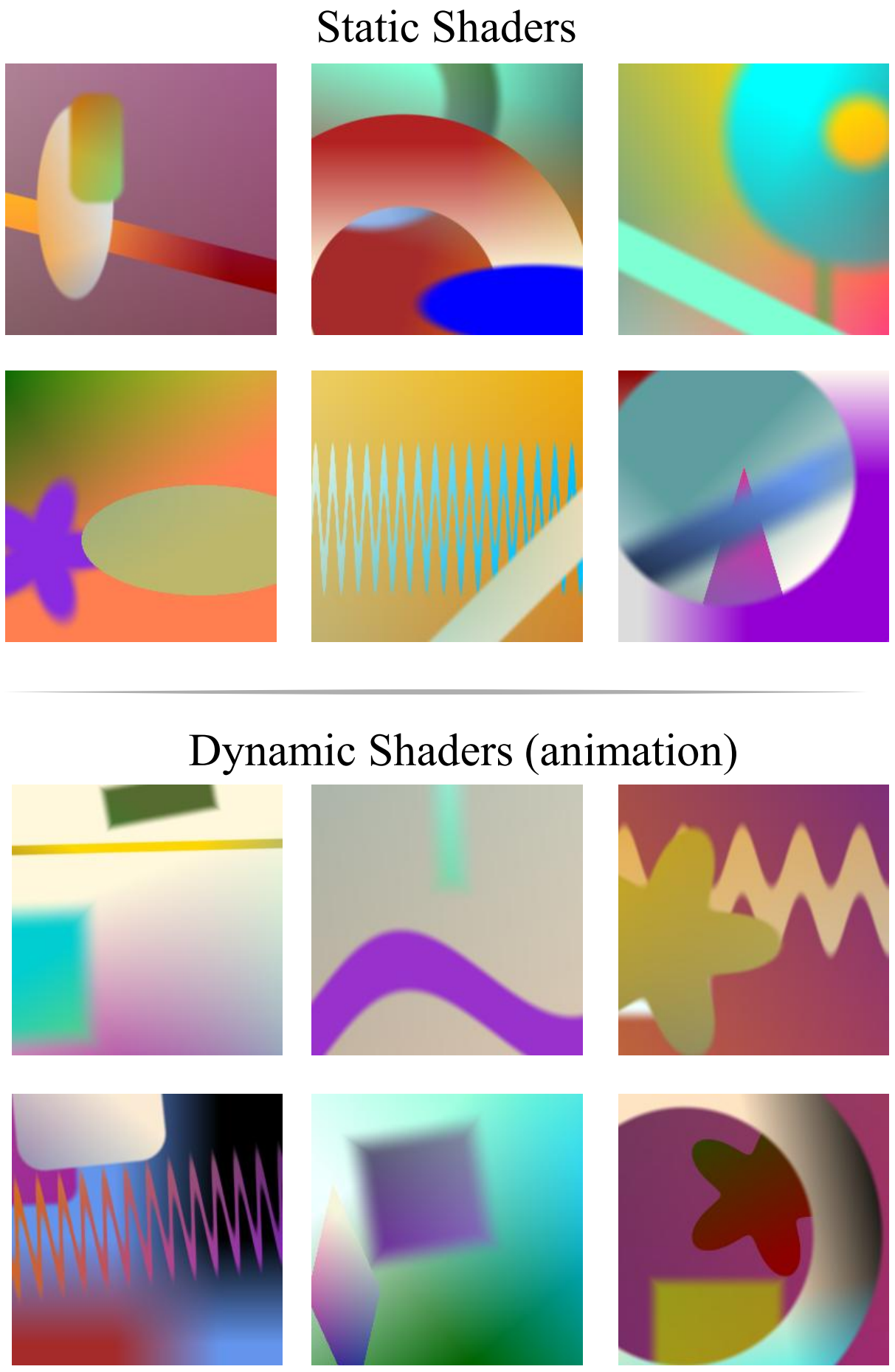

\centering
\animategraphics[
    autoplay,
    loop,
    width=\linewidth
]{8}{Figures/DS_show}{1}{8}
\caption{Representative examples from \textsc{ShadeSet}. Top: static shaders,
each rendered to a single image, spanning varying shape counts, colors, and
gradient fills. Bottom: dynamic shaders, each shown as an embedded animation
illustrating the additional motion (translation, rotation, and scaling)
present in the dynamic subset. Animations are playable in Adobe
Acrobat/Reader; viewers without JavaScript support display only the first
frame.}
\label{fig:shadeset-examples}
\end{figure}

\subsection{\textsc{ShadeSet} Dataset}
\label{sec:shadeset}
To train and evaluate ShaderArt, we introduce \textsc{ShadeSet}, a procedurally generated dataset of GLSL shaders paired with their rendered output.

\textbf{Shader generation.}
Each shader is produced by a template-based, string-substitution generation engine rather than an abstract syntax tree: a fixed \texttt{main()} skeleton is combined with a procedurally assembled shader body, in which each shape is expressed as an analytic signed-distance-function (SDF) or mask, and multiple shapes are composited via alpha-based \texttt{mix()} blending. Each scene contains between one and three shapes drawn from a fixed set of eleven primitive types: circle, square, rectangle, ellipse, rounded rectangle, rhombus, line, ring, triangle, star, and wave. Shape position is sampled uniformly at integer pixel coordinates in $[10 .. 246]$ within a $256\times256$ canvas, with per-shape size ranges specified individually for each primitive type. Edge smoothness (blur) is sampled uniformly in $[1 .. 15]$ pixels. Fill color is either a solid color or a gradient of two or four colors, with all colors --- including the background --- drawn from a fixed 50-color CSS palette rather than sampled directly in RGB space; gradient position, rotation, and smoothness are randomized per shape following the same procedure as the shape geometry itself.

\textbf{Rendering.}
Shaders are rendered using a ShaderToy-compatible pipeline built on PyGame and PyOpenGL (OpenGL 3.3 core profile), executed headlessly via \texttt{xvfb-run}. All shaders are rendered at a fixed resolution of $256\times256$ pixels (\texttt{iResolution}).

\textbf{Static and dynamic subsets.}
\textsc{ShadeSet} consists of two parallel subsets of 90,000 shaders each, totaling 180,000 shaders. Shaders in the static subset contain no time-dependent behavior:
\texttt{iTime} does not appear in the shader code, and each shader is
rendered to a single image. In the dynamic subset, each shape is
independently assigned up to four transformations --- self-rotation,
linear drift, rotation about an arbitrary point in space, and a
sinusoidal scale pulse --- each applied with probability 0.25, so a
shape may receive any subset of the four transformations, including
none. Every applied transformation is driven continuously by
\texttt{iTime} for the full duration of the render; no transformation is
gated to a sub-interval of the animation. Each dynamic shader is
rendered at eight uniformly spaced time steps, $iTime = k/8$ for $k \in
\{0, \dots, 7\}$, spanning a fixed one-second window.

\textbf{Dataset size and splits.}
Each subset (static and dynamic) contains 90,000 shaders, evenly divided into three shape-count buckets of 30,000 shaders each (one, two, and three shapes). Within each bucket, shaders are split by generation index into 27,000 training and 3,000 test shaders, yielding 81,000 training and 9,000 test shaders per subset, and 162,000 training and 18,000 test shaders across both subsets combined. No filtering, deduplication, or visibility checks are applied at any stage: GLSL source files are written prior to rendering and are retained even in cases of rendering failure.

\subsection{Model Architecture}
\label{sec:architecture}
ShaderArt fine-tunes Qwen2.5-VL-7B-Instruct with Low-Rank Adaptation (LoRA)
applied on top of an otherwise frozen backbone; no architectural modifications
are made to the base model. The model receives an input image together with a
fixed textual instruction (given in full in Appendix C of the supplementary
material) and is trained to output the corresponding GLSL shader source as
plain text, without any additional structured formatting.

\textbf{LoRA adapters.} We apply two independent LoRA adapters to each model,
following the same architecture but with independently chosen ranks. In
both cases, the language model receives adapters on the attention
projections \texttt{q\_proj}, \texttt{k\_proj}, \texttt{v\_proj}, and
\texttt{o\_proj} of all 28 decoder layers, and the vision encoder, whose
base weights are frozen prior to adaptation, receives a separate adapter
applied to both the attention (\texttt{qkv}, \texttt{proj}) and MLP
(\texttt{gate\_proj}, \texttt{up\_proj}, \texttt{down\_proj}) projections
of all 32 ViT blocks. Our static model uses language-model rank $r{=}32$
and vision-encoder rank $r_v{=}64$; our dynamic model uses $r{=}64$ and
$r_v{=}32$. The patch merger is left unadapted in both models. We report
the effect of varying both adapter ranks, for the static model, as an
ablation in Appendix A of the supplementary material.

\textbf{Image preprocessing.}
Although \textsc{ShadeSet} images are rendered at $256\times256$, we upscale them via
bilinear interpolation to $512\times512$ before feeding them to the model, which
we found improves performance.

\textbf{Dynamic (animated) shaders.}
For dynamic shaders, all eight frames of an animation are provided to the
model simultaneously within a single user turn, using Qwen2.5-VL's native
multi-image input path: each frame is inserted as an independent still image
(temporal grid $t=1$), in temporal order $f_0 \rightarrow f_7$, and the
model's standard multi-image handling concatenates their post-merger visual
tokens in that same order ahead of the text prompt. At our chosen resolution
of $512\times512$, this yields 324 visual tokens per frame, or 2{,}592 visual
tokens per sample in total. Frames are never averaged or batched together. The model receives no
timestamp, frame-index, or temporal embedding: frame order is conveyed only
by each frame's position in the token sequence, so the model must infer
motion purely from the ordered frames, without access to the time spacing
between them (\texttt{iTime}).

In addition to the eight frames, the dynamic model is conditioned on a
\emph{prior shader}: a static-shader prediction obtained by running the
trained static model (Section~\ref{sec:sft}) on the animation's first frame,
$f_0$. This prior code is appended as plain text after the frames and before
the generation cue, following the fixed prompt, and provides the dynamic
model with an initial, single-frame guess at the underlying shape composition
to refine using the full animation. The prior shader lies entirely within the
prompt region of the input and is never used as a supervision target.

\begin{figure}[t]
\centering
\begin{tikzpicture}[
    every node/.style={font=\scriptsize},
    stagebox/.style={rounded corners=4pt, line width=0.6pt},
    iobox/.style={draw=black!45, rounded corners=2pt, minimum height=0.85cm, minimum width=2.15cm,
                align=center, fill=black!3, inner sep=2pt, line width=0.5pt},
    modelbox/.style={rounded corners=3pt, minimum height=0.85cm, minimum width=2.35cm,
                align=center, inner sep=2pt, line width=0.8pt},
    arrow/.style={-{Latex[length=1.5mm, width=1.3mm]}, line width=0.6pt},
    caplbl/.style={font=\tiny\itshape, align=center},
    stagelbl/.style={font=\tiny\bfseries, fill=white, rounded corners=3pt, inner sep=2.5pt, draw, line width=0.5pt}
]

\draw[stagebox, draw=blue!55!black, fill=blue!3] (0,9.9) rectangle (8.3,11.75);
\node[stagelbl, draw=blue!55!black, text=blue!45!black, anchor=west] at (0.2,11.6)
    {Step 1: Train Static Model \textnormal{(on static split)}};

\node[iobox] (img) at (1.35,10.7) {\faImage\\[1pt]Target image};
\node[modelbox, draw=blue!55!black, fill=blue!8] (static) at (4.15,10.7)
    {\textcolor{blue!55!black}{\faFire}\ \textbf{Static Model}\\(SFT+GRPO)};
\node[iobox] (staticout) at (6.95,10.7) {\faFileCode\\[1pt]Predicted shader code};

\draw[arrow] (img) -- (static);
\draw[arrow] (static) -- (staticout);
\node[caplbl, text=blue!35!black] at (4.15,10.12) {trained on static split};

\draw[stagebox, draw=violet!55!black, fill=violet!3] (0,7.0) rectangle (8.3,8.85);
\node[stagelbl, draw=violet!55!black, text=violet!45!black, anchor=west] at (0.2,8.7)
    {Step 3: Train Dynamic Model \textnormal{(on dynamic split)}};

\node[iobox] (frames) at (1.35,7.8) {\faFilm\\[1pt]8 animation frames};
\node[modelbox, draw=violet!55!black, fill=violet!8] (dynamic) at (4.15,7.8)
    {\textcolor{violet!55!black}{\faFire}\ \textbf{Dynamic Model}\\(SFT+GRPO)};
\node[iobox] (dynout) at (6.95,7.8) {\faFileCode\\[1pt]Predicted shader code};

\draw[arrow] (frames) -- (dynamic);
\draw[arrow] (dynamic) -- (dynout);
\node[caplbl, text=violet!35!black] at (4.15,7.22) {trained on dynamic split, fresh LoRA init};

\begin{scope}[yshift=0.6cm]
\draw[stagebox, draw=green!40!black, fill=green!3] (0,3.6) rectangle (8.3,5.45);
\node[stagelbl, draw=green!40!black, text=green!30!black, anchor=west] at (0.2,5.3)
    {Step 2: Produce Prior Shader \textnormal{(frozen static model)}};

\node[iobox] (f0) at (1.35,4.4) {\faFilm\\[1pt]First frame $f_0$};
\node[modelbox, draw=green!40!black, fill=green!8] (staticfrozen) at (4.15,4.4)
    {\textcolor{green!30!black}{\faSnowflake}\ \textbf{Static Model}\\(SFT+GRPO, frozen)};
\node[iobox] (prior) at (6.95,4.4) {\faFileCode\\[1pt]Prior shader};

\draw[arrow] (f0) -- (staticfrozen);
\draw[arrow] (staticfrozen) -- (prior);
\node[caplbl, text=green!25!black] at (4.15,3.82) {copy of fully trained static model};
\end{scope}
\draw[arrow] (prior.north) -- ++(0,1.0) -| ($(dynamic.south)+(0,-0.3)$);
\node[font=\tiny, anchor=south] at ($(prior.north)+(-1.5,0.95)$) {prior shader};

\end{tikzpicture}
\caption{Overview of the training pipeline. (1) The static model is
trained with LoRA, first via supervised fine-tuning and then further
refined with edge-selection GRPO (Section~\ref{sec:grpo}), on
\textsc{ShadeSet}'s static split. (2) The resulting static model is
frozen. (3) To train the dynamic model, the first frame of each animation
is passed through the frozen static model to obtain a \emph{prior shader};
this prior, together with all eight animation frames, is supplied as
input to the dynamic model, which is trained from a fresh LoRA
initialization on the Qwen2.5-VL-7B-Instruct backbone (independent of the
static model's weights), first via supervised fine-tuning and then
further refined with edge-selection GRPO, following the same two-stage
procedure as the static model.}
\label{fig:sft-pipeline}
\end{figure}
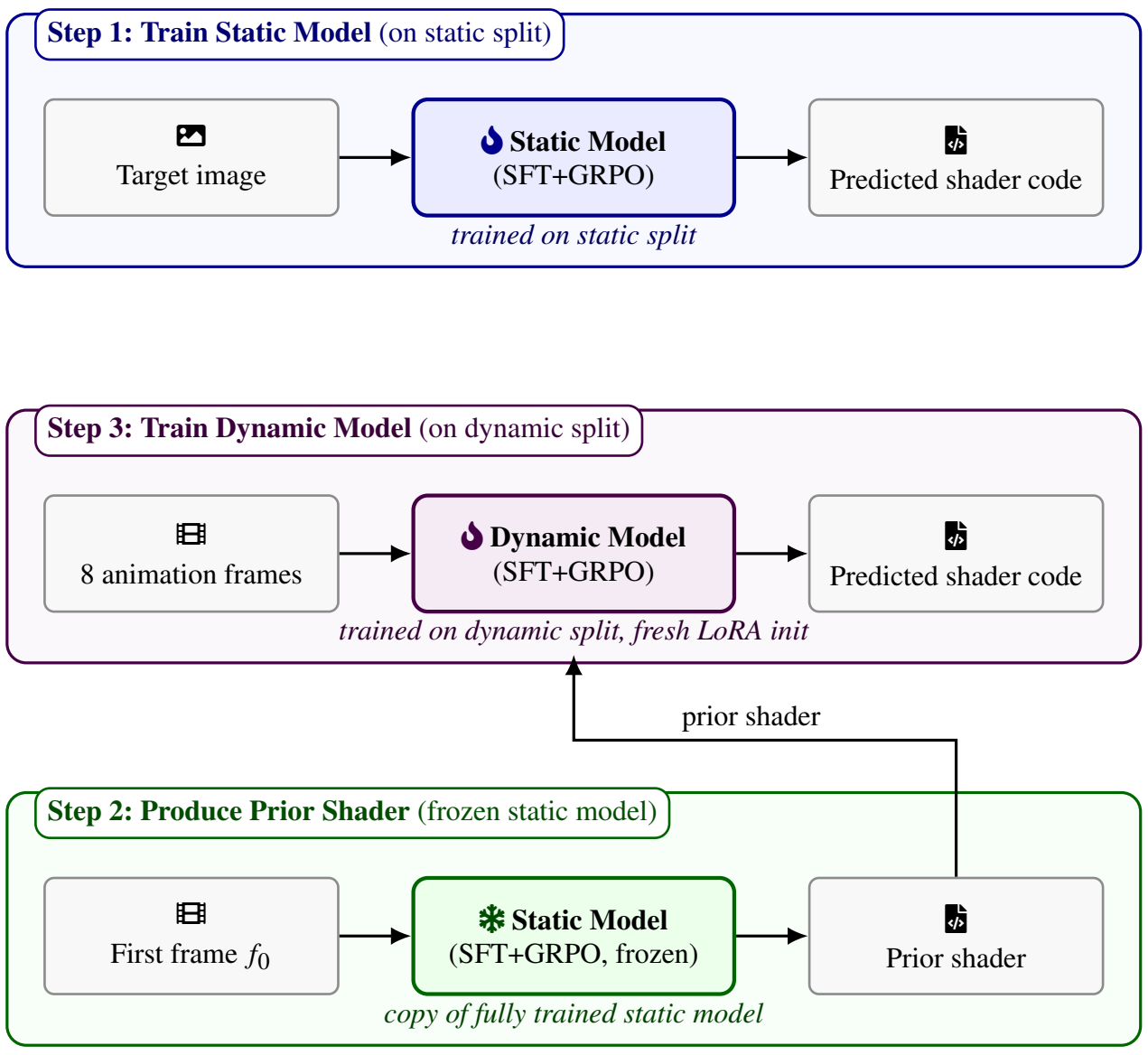

\subsection{Stage 1: Supervised Fine-tuning}
\label{sec:sft}
Before reinforcement learning, we first fine-tune both the static and dynamic
variants of ShaderArt with standard supervised fine-tuning (SFT), training the
LoRA adapters described in Section~\ref{sec:architecture} with a standard
next-token cross-entropy objective over the target GLSL code tokens. The
static and dynamic variants are two independently trained models sharing the
same architecture but differing in their input and training data; each is
further refined with GRPO after this SFT stage, as described in
Section~\ref{sec:grpo}.

\textbf{Static model.}
The static model is trained directly from the Qwen2.5-VL-7B-Instruct
checkpoint on the static split of \textsc{ShadeSet}, learning to map a single input
image to its corresponding GLSL shader code. Training runs for one epoch over
the static training set. The resulting SFT checkpoint is then further
refined with GRPO (Section~\ref{sec:grpo}); it is this final, GRPO-refined static model that we report as our static ShaderArt model, and that serves as the prior-shader source for the dynamic model described next.

\textbf{Dynamic model.}
The dynamic model uses independently chosen LoRA ranks ($r{=}64$,
$r_v{=}32$; Section~\ref{sec:architecture}) and is trained from a fresh
LoRA initialization on the Qwen2.5-VL-7B-Instruct backbone, rather than
being warm-started from the static model's trained weights. It is
fine-tuned for one epoch on the dynamic split of \textsc{ShadeSet}, before
itself being further refined with GRPO (Section~\ref{sec:grpo}). As
described in Section~\ref{sec:architecture}, each dynamic training example
additionally includes a prior shader: a prediction produced by running the
(frozen) fully trained static model on the animation's first frame, $f_0$.
These predictions are computed once for the entire dynamic training set
prior to training, rather than generated on the fly at each step, and are
then treated as fixed conditioning input. At inference time, the same
procedure is followed: the static model is first run on $f_0$ to obtain a
prior shader, which is then supplied to the dynamic model together with
all eight frames.

The SFT stage is optimized with AdamW at a learning rate of $1\text{e-}4$,
weight decay of $0.01$, and gradient clipping at a maximum norm of $1.0$,
using bf16 precision, a per-device batch size of 1, and gradient
accumulation over 4 steps (effective batch size 4). The GRPO stage is optimized with AdamW at a learning rate of $1\text{e-}6$ and uses a
per-device batch size of 1 with no gradient accumulation and gradient
checkpointing enabled; training runs for a fixed 500 optimizer steps
rather than a full epoch, using group size $G=15$, reward-softmax
temperature $T$ and edge-selection parameter $n_{\text{edges}}$ as
reported for each configuration (Table~\ref{tab:grpo-sweep}), KL
coefficient $\beta = 0.04$, unscaled rewards (\texttt{scale\_rewards=none}), and the standard GRPO
loss formulation (\texttt{loss\_type=grpo}), implemented using the TRL
library \cite{von2020trl}. These GRPO settings apply identically to both
the static and dynamic models.

\subsection{Stage 2: Reinforcement Learning with GRPO}
\label{sec:grpo}

After supervised fine-tuning, we further refine \emph{both} the static and
dynamic ShaderArt models using Group Relative Policy Optimization (GRPO)
\cite{shao2024deepseekmath}, directly optimizing for visual similarity
between the rendered output of a generated shader and its target image(s).
GRPO is necessary here because visual similarity can only be evaluated
after the generated code is compiled and rendered, and this
code-to-image pipeline is not differentiable: the model's output consists
of discretely sampled tokens that must first be compiled into a running
shader program before any visual comparison is possible, so standard
cross-entropy supervision cannot express this objective, motivating a
reinforcement learning formulation instead. The static and dynamic models
are refined independently, each starting from its own SFT checkpoint
(Section~\ref{sec:sft}), following the same procedure described below; the
only difference between them is how the reward is computed from rendered
output, detailed next.

\textbf{Reward computation.}
For a given target $I_{\text{target}}$, the current policy $\pi_\theta$
samples a group of $G$ candidate shader completions, each of which is
rendered to produce an image $I_g$, $g \in \{1, \dots, G\}$. For the
static model, $I_{\text{target}}$ is a single target image, and each
candidate is scored by its CLIP \cite{radford2021learning} cosine
similarity to that image, clipped at zero:
\begin{equation}
c_g =
\begin{cases}
\max\big(\cos(\mathrm{CLIP}(I_g), \mathrm{CLIP}(I_{\text{target}})),\, 0\big) & \text{if rendering succeeds}, \\[4pt]
0 & \text{if rendering fails.}
\end{cases}
\end{equation}
For the dynamic model, each candidate completion $o_g$ is instead rendered
to a sequence of eight frames, $I_g = (I_g^{(1)}, \dots, I_g^{(8)})$,
compared against the eight ground-truth target frames
$I_{\text{target}} = (I_{\text{target}}^{(1)}, \dots, I_{\text{target}}^{(8)})$.
The per-candidate score is the mean of the eight clipped per-frame CLIP
similarities,
\begin{equation}
c_g =
\begin{cases}
\dfrac{1}{8}\displaystyle\sum_{k=1}^{8} \max\big(\cos(\mathrm{CLIP}(I_g^{(k)}), \mathrm{CLIP}(I_{\text{target}}^{(k)})),\, 0\big) & \text{if rendering succeeds}, \\[8pt]
0 & \text{if rendering fails.}
\end{cases}
\end{equation}
so that a candidate is rewarded for matching the target's appearance
consistently across the animation, rather than at any single frame. In
both cases, a completion is considered a rendering failure if it is empty
after post-processing, if the renderer returns no image for any required
frame, or if shader compilation raises an error; in all such cases $c_g$
is set to exactly zero rather than excluded from the group, so failed
completions still participate in, and are penalized by, the reward
computation below.

Raw scores $c_g$ (static or dynamic) are converted into a reward via a
temperature-scaled softmax over the group,
\begin{equation}
r_g = \frac{\exp\!\big((c_g - \max_j c_j)/T\big)}{\sum_{j=1}^{G} \exp\!\big((c_j - \max_j c_j)/T\big)},
\end{equation}
where $T$ is a fixed temperature hyperparameter controlling the sharpness of
the reward signal (the $\max_j c_j$ subtraction is used only for numerical
stability and does not affect the resulting distribution). Because the
softmax is applied \emph{within} each group of completions for the same
target, rewards are inherently group-relative even before the GRPO
advantage is computed.

\textbf{Edge-selection GRPO advantage.}
Given group rewards $\{r_g\}_{g=1}^G$, we compute a group-relative advantage
following GRPO, but restrict which completions actually receive a non-zero
learning signal. Let $\mathrm{KeepSet}$ denote the $n$ highest- and $n$
lowest-reward completions in the group ($|\mathrm{KeepSet}| = 2n \le G$),
where $n$ is a hyperparameter we refer to as \texttt{n\_edges}. Completions
outside $\mathrm{KeepSet}$ have their reward replaced by the mean reward of
the kept completions:
\begin{equation}
\tilde{r}_g =
\begin{cases}
r_g & \text{if } g \in \mathrm{KeepSet}, \\[4pt]
\dfrac{1}{2n}\displaystyle\sum_{i \in \mathrm{KeepSet}} r_i & \text{otherwise.}
\end{cases}
\end{equation}
The GRPO advantage is then computed as the mean-centered (but not
variance-normalized) reward,
\begin{equation}
A_g = \tilde{r}_g - \frac{1}{G}\sum_{j=1}^{G} \tilde{r}_j.
\end{equation}
Since the masked completions are all set to exactly the mean of the kept
set, and the overall group mean after masking still equals that same value,
every masked completion receives $A_g = 0$ exactly: it remains in the batch
and contributes to the KL term below, but receives no policy-gradient
signal. We restrict learning to the best and worst completions because CLIP
similarity occupies a compressed range: even clearly different images often
score around 0.8, so middle-ranked completions within a group differ by
small gaps that are unreliable as a learning signal, while the extremes
carry the clearest signal. In practice, this is more effective than the
unfiltered variant, which we refer to as GRPO without edge selection: it
applies no masking, so all $G$ completions in each group retain their own
softmax reward and contribute a policy gradient. We compare both settings, along with a full sweep over $n_{\text{edges}}$ and
$T$, in Tables~\ref{tab:grpo-sweep} and \ref{tab:grpo-sweep-dynamic}. This
edge-selection procedure and the reward-softmax formulation above are
identical for the static and dynamic models; only the underlying score
$c_g$ differs, as described above.

\textbf{Policy update and regularization.}
Completions are sampled from the current policy using temperature sampling
($\tau = 1.2$, top-$p=1$, no nucleus or beam-search truncation), so that
diversity within a group arises solely from stochastic decoding rather than
prompt or structural variation. We optimize the standard GRPO importance-weighted, clipped
policy-gradient objective, following the clipping mechanism introduced by
PPO~\cite{schulman2017proximal}, regularized by a Kullback--Leibler penalty
against a frozen reference policy $\pi_{\text{ref}}$ initialized from the
corresponding SFT checkpoint (Section~\ref{sec:sft}):
\begin{equation}
\begin{split}
\mathcal{J}_{\text{GRPO}}(\theta) =
\mathbb{E}\Bigg[
\frac{1}{G}\sum_{g=1}^{G} \min\!\Big(\rho_g(\theta)\, A_g,\ \mathrm{clip}(\rho_g(\theta), 1-\epsilon, 1+\epsilon)\, A_g\Big) \\
- \beta\, D_{\mathrm{KL}}\!\big(\pi_\theta \,\|\, \pi_{\text{ref}}\big)
\Bigg],
\end{split}
\end{equation}
where $\rho_g(\theta) = \pi_\theta(o_g) / \pi_{\theta_{\text{old}}}(o_g)$ is
the importance ratio for completion $o_g$, and $\beta = 0.04$ is applied
throughout training rather than disabled, in contrast to the KL-free
formulation used in some GRPO variants. For each model, only its own
language-model LoRA adapter receives gradient updates during this stage;
the vision-encoder LoRA adapter and the full backbone remain frozen,
matching the reference policy used for the KL term.

\textbf{Training data and duration.}
The static model's GRPO stage trains on the static-shader training split
used for its SFT stage (Section~\ref{sec:shadeset}), using only the target image
as input; the dynamic model's GRPO stage trains on the dynamic-shader
training split, using the eight animation frames and prior shader as
input, exactly as in its SFT stage (Section~\ref{sec:sft}). In neither case
is ground-truth shader code ever shown to the model during GRPO training.
Rather than training to convergence over the full dataset, we run GRPO for
a short, fixed number of optimizer steps as a targeted refinement on top
of each model's SFT checkpoint; the full $n_{\text{edges}}$/$T$ sweep for
both models is reported in Tables~\ref{tab:grpo-sweep} and
\ref{tab:grpo-sweep-dynamic}.
\begin{figure*}[t]
\centering
\includegraphics[width=0.9\textwidth]{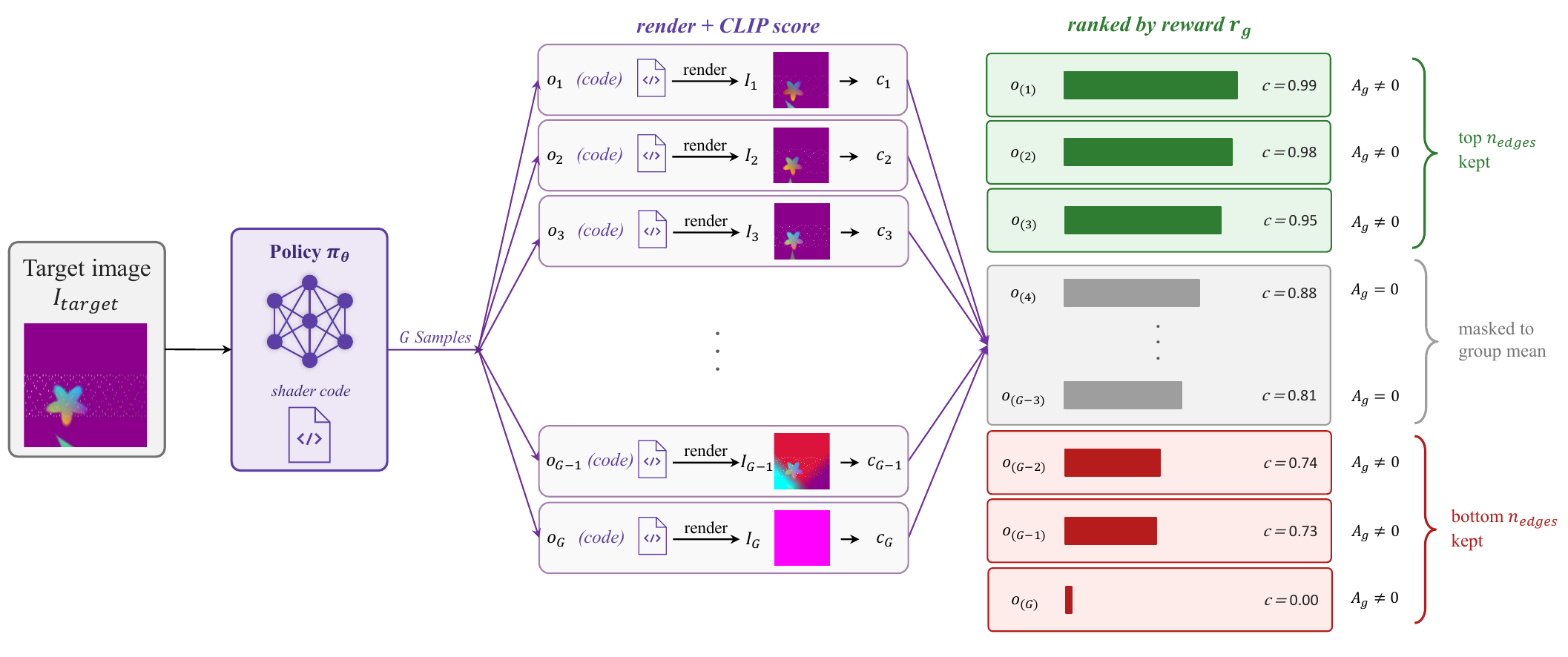}
\caption{Edge-selection GRPO. For each target image, the policy samples a group of $G$ candidate shaders; each candidate $o_g$ is rendered independently to an image $I_g$ and scored by its CLIP similarity $c_g$ to the target. Candidates are ranked by their group-relative reward, and only the $n_{\text{edges}}$ highest- and $n_{\text{edges}}$ lowest-scoring completions contribute to the policy gradient. The remaining $G - 2n_{\text{edges}}$ completions have their reward replaced by the mean of the kept set, yielding an advantage of exactly zero: they remain in the batch and contribute to the KL term, but provide no learning signal. Candidates that fail to compile or render receive $c_g = 0$ and are therefore penalized as worst-case samples. Bar lengths indicate CLIP similarity; values shown are illustrative.}
\label{fig:grpo-edges}
\end{figure*}
\section{Experiments and Results}
\label{sec:experiments}

\subsection{Implementation Details}
\label{sec:impl-details}

Unless otherwise noted, all reported ShaderArt results use the static model
described in Section~\ref{sec:sft}, fine-tuned with GRPO
(Section~\ref{sec:grpo}) using group size $G=15$, reward softmax temperature
$T=0.005$, and edge-selection parameter $n_{\text{edges}}=3$; dynamic results
use the corresponding dynamic model.

\textbf{Evaluation protocols.} We use two evaluation sets. Comparisons
against baselines (Tables~\ref{tab:main-results} and
\ref{tab:main-results-dynamic}) use a stratified 900-example subset of each
test split, consisting of 300 examples per shape count (one, two, and three
shapes), sampled uniformly at random within each group; its size was set by
the cost of querying the commercial models. Ablations
(Tables~\ref{tab:grpo-sweep} and \ref{tab:grpo-sweep-dynamic}) use the full
9{,}000-example test split of each subset.

\textbf{Hyperparameter selection.} Stage~1 hyperparameters (LoRA ranks and
input resolution) were selected by training loss. Stage~2 hyperparameters
($T$ and $n_{\text{edges}}$) were selected on the 900-example subset above,
which is part of the test split; the remaining 8{,}100 test examples were
not used for any selection. The comparison against commercial models does
not depend on this choice: the SFT-only model, which involves no Stage~2
hyperparameters, already outperforms all commercial baselines in visual
fidelity (Tables~\ref{tab:main-results} and \ref{tab:main-results-dynamic}).

\subsection{Baselines}
\label{sec:baselines}

We compare ShaderArt against the following baselines:
\begin{itemize}
    \item \textbf{Base Qwen2.5-VL-7B}: the unmodified, pretrained backbone,
    prompted zero-shot with the same instruction used for ShaderArt, without
    any task-specific fine-tuning.
    \item \textbf{GPT-5.5 and Gemini 3.1 Pro}: general-purpose commercial
    vision-language models, prompted directly with a reference image and
    asked to produce GLSL shader code reproducing it, without any
    fine-tuning or task-specific adaptation. We treat GPT-5.5 as our primary
    point of comparison, since it consistently achieves better CLIP and L1
    scores than Gemini 3.1 Pro (Table~\ref{tab:main-results}).
\end{itemize}
Ablated variants of ShaderArt are described in Section~\ref{sec:ablations}.

\subsection{Metrics}
\label{sec:metrics}
We evaluate all models using three complementary metrics computed between
each model's rendered output and the ground-truth target on the
\textsc{ShadeSet} test splits (averaged over all eight frames for dynamic
shaders): \textbf{CLIP similarity}, the cosine
similarity between CLIP (ViT-B/32) image embeddings of the rendered and target images (Section~\ref{sec:grpo}), capturing high-level visual and semantic
correspondence, from which we also report \textbf{CLIP distance}
($1 - \text{CLIP similarity}$) when summarizing relative improvements. We
report CLIP similarity as a continuous score rather than thresholding it
into a binary success/failure judgment, since what constitutes a visually
adequate match is inherently graded and context-dependent, and no single
threshold would meaningfully separate ``good'' from ``bad'' reproductions
across the range of scenes in our test set; \textbf{pixel-wise L1
distance}, the mean absolute per-pixel difference between the rendered
and target images, capturing low-level pixel-accurate reconstruction; and
\textbf{compilation rate}, the percentage of test examples for which a
model's generated shader code compiles and renders successfully. Because CLIP similarity and L1 distance are undefined for code that fails to compile or render, both are computed only over each model's successfully rendered outputs, while compilation rate is reported separately over the full evaluation set. We deliberately do not merge the two into a single score: assigning failed outputs any fixed penalty would impose an arbitrary trade-off between compilation and visual fidelity, especially since CLIP similarity occupies a compressed range (even the base Qwen2.5-VL model, whose outputs are unrecognizable (Figure~\ref{fig:qualitative-grid}), averages a similarity of 0.81). Compilation rate should therefore be read alongside the two visual metrics.

Because each model is scored on its own rendered subset, we verify that
this does not favor ShaderArt. On the static subset
(Table~\ref{tab:main-results}), GPT-5.5 and ShaderArt render approximately
893 and 838 of 900 examples, so at least ${\sim}831$ are shared and at most
${\sim}62$ are rendered only by GPT-5.5. For GPT-5.5 to merely match
ShaderArt on the shared examples, those ${\sim}62$ would need an average
CLIP distance of ${\sim}0.37$ (twice that of the base model) and L1
distance of ${\sim}0.40$. On the dynamic subset
(Table~\ref{tab:main-results-dynamic}), at most ${\sim}14$ examples are
GPT-only and would require an average CLIP distance above 1.5, which is not
attainable in practice. ShaderArt's advantage therefore holds on the common
subset as well.

\subsection{Main Results}
\label{sec:main-results}

Tables~\ref{tab:main-results} and \ref{tab:main-results-dynamic} report
results for the static and dynamic models, respectively. On static shaders,
ShaderArt reduces CLIP distance by 61.1\% and L1 distance by 30.7\% relative
to GPT-5.5, the strongest commercial baseline; on dynamic shaders, the
reductions are 66.2\% and 47.1\%. GPT-5.5 achieves the highest compilation
rate on both subsets, while ShaderArt's compilation rate exceeds Gemini 3.1
Pro's on both and nearly matches GPT-5.5 on dynamic shaders (98.4\% vs.\
99.3\%).

\begin{table}[t]
\centering
\caption{Static results: ShaderArt compared against baselines on the
stratified 900-example subset of \textsc{ShadeSet}'s static test split
(Section~\ref{sec:impl-details}). CLIP Distance
($1 - $ CLIP similarity, Section~\ref{sec:grpo}) and L1 distance are
computed only over examples that rendered successfully; lower values
indicate better performance for both. Compiled reports the percentage of
the 900 examples that rendered without error for each model.}
\label{tab:main-results}
\setlength{\tabcolsep}{2pt}
\begin{tabular}{lccc}
\toprule
Model & CLIP Dist $\downarrow$ & L1 Dist $\downarrow$ & Compiled (\%) $\uparrow$ \\
\midrule
Base Qwen2.5-VL      & 0.1858 & 0.3984 & 27.4 \\
GPT-5.5               & 0.0406 & 0.0789 & \textbf{99.2} \\
Gemini 3.1 Pro        & 0.0454 & 0.0903 & 88.7 \\
SFT-only ShaderArt    & 0.0172 & 0.0564 & 89.4 \\
GRPO w/o edge selection & 0.0171 & \textbf{0.0546} & 89.3 \\
\textbf{ShaderArt (full)} & \textbf{0.0158} & 0.0547 & 93.1 \\
\bottomrule
\end{tabular}
\end{table}

\begin{table}[t]
\centering
\caption{Dynamic results: ShaderArt compared against baselines on the
stratified 900-example subset of \textsc{ShadeSet}'s dynamic test split
(Section~\ref{sec:impl-details}). CLIP Distance ($1 - $ CLIP similarity, averaged over all eight
frames of each animation, Section~\ref{sec:grpo}) and L1 distance are
computed only over examples that rendered successfully; lower values
indicate better performance for both. Compiled reports the percentage of
the 900 examples that rendered without error for each model. ``GRPO''
denotes GRPO without edge selection, abbreviated here for space.}
\label{tab:main-results-dynamic}
\setlength{\tabcolsep}{4pt}
\begin{tabular}{lccc}
\toprule
Model & CLIP Dist $\downarrow$ & L1 Dist $\downarrow$ & Compiled (\%) $\uparrow$ \\
\midrule
Base Qwen2.5-VL          & 0.1618 & 0.4147 & 64.8 \\
GPT-5.5                  & 0.0355 & 0.0984 & \textbf{99.3} \\
Gemini 3.1 Pro           & 0.0875 & 0.2319 & 85.9 \\
SFT-only ShaderArt       & 0.0126 & 0.0546 & 90.0 \\
GRPO                     & 0.0126 & 0.0545 & 92.6 \\
\textbf{ShaderArt (full)} & \textbf{0.0120} & \textbf{0.0521} & 98.4 \\
\bottomrule
\end{tabular}
\end{table}

\subsection{Qualitative Results}
\label{sec:qualitative}
\begin{figure}[t]
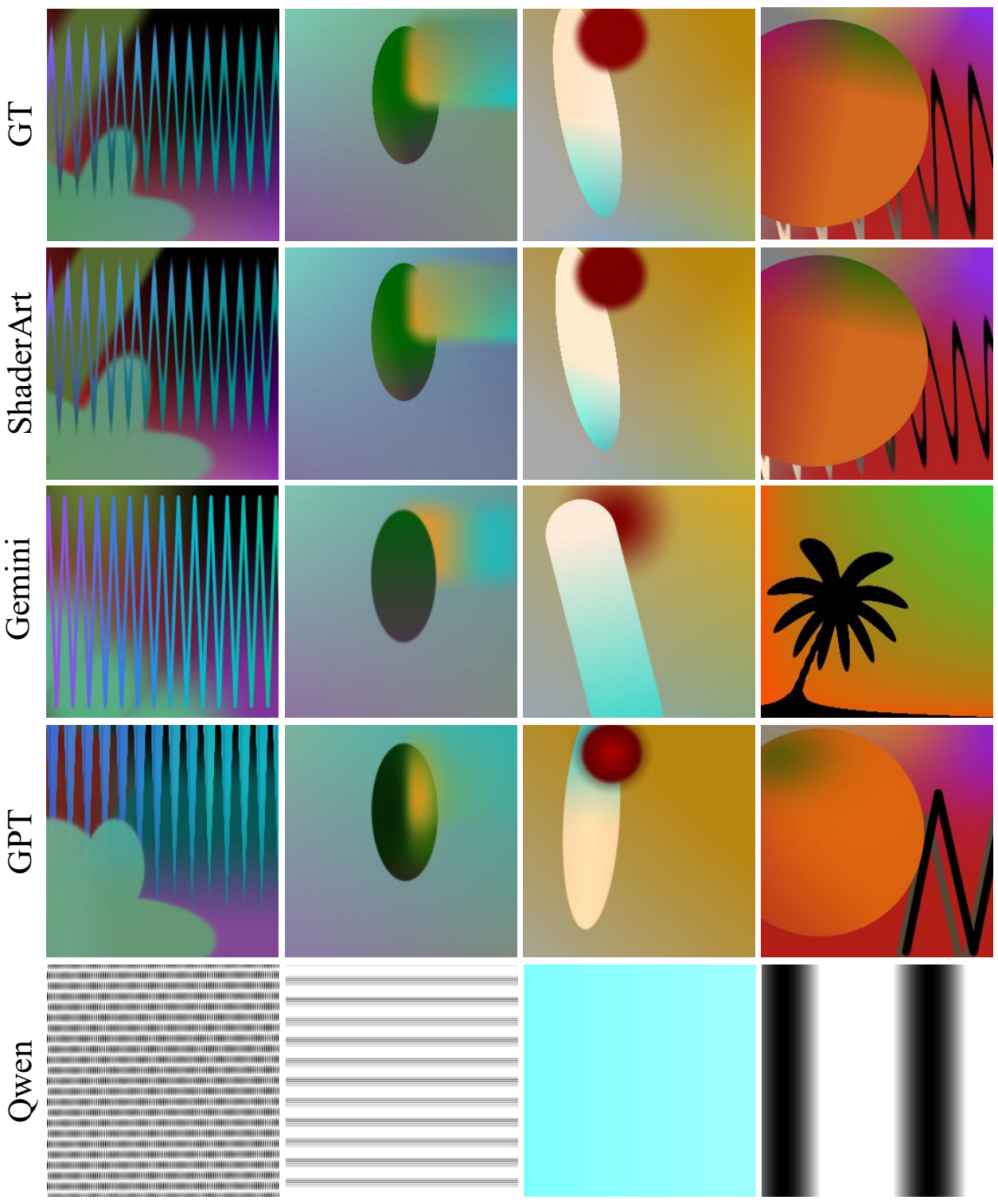

\centering
\animategraphics[
    autoplay,
    loop,
    width=\linewidth
]{8}{Figures/compare_api}{1}{8}
\caption{Qualitative comparison between target images and shaders generated
by ShaderArt and baseline models (GT, ShaderArt, Gemini, GPT, and base
Qwen2.5-VL, top to bottom). The two left columns show static examples; the
two right columns show dynamic examples, embedded as an animation. Static
columns remain fixed across all eight frames, while dynamic columns play the
full 8-frame animation cycle. Playable in Adobe Acrobat/Reader; viewers
without JavaScript support display only the first frame.}
\label{fig:qualitative-grid}
\end{figure}

Figure~\ref{fig:qualitative-grid} shows representative target images
alongside renders produced by ShaderArt and each baseline, spanning both
static and dynamic examples. ShaderArt closely tracks the target across all
examples shown, including the dynamic cases where it must additionally
reproduce motion, while baseline models exhibit varying degrees of visual
divergence from the target: GPT and Gemini often approximate color and
rough composition but diverge in shape or fine detail, and the
non-fine-tuned Qwen2.5-VL backbone fails to produce recognizable
compositions altogether.

\subsection{Ablations}
\label{sec:ablations}

We ablate two key design choices in our GRPO training stage using two
variants of ShaderArt: \textbf{SFT-only ShaderArt}, our model after
supervised fine-tuning (Section~\ref{sec:sft}) and before GRPO, which
isolates the contribution of reinforcement learning; and \textbf{GRPO
without edge selection}, trained with the same GRPO setup but with no
masking, so that all $G=15$ completions contribute to the policy gradient,
which isolates the contribution of edge selection
(Section~\ref{sec:grpo}). Both
comparisons are included in Table~\ref{tab:main-results} above: on this
900-example subset, edge selection reduces CLIP distance by 7.6\% relative
to GRPO without edge selection on the static model, with L1 distance
essentially unchanged (0.0547 vs.\ 0.0546), and by 4.8\% and 4.4\%
respectively on the dynamic model (Table~\ref{tab:main-results-dynamic}).
The full sweep over $n_{\text{edges}}$ and reward temperature $T$ for both
models, evaluated on the complete 9{,}000-example test split, is reported
in Tables~\ref{tab:grpo-sweep} and \ref{tab:grpo-sweep-dynamic}; on this
larger evaluation set, the best static configuration ($T{=}0.005$,
$n_{\text{edges}}{=}3$) reduces CLIP distance by 23.8\% and L1 distance by
10.8\% relative to GRPO without edge selection at the same temperature, a
larger gain than GRPO itself provides over the SFT-only baseline. The
corresponding improvement on the dynamic model at the same configuration is
smaller (1.5\% CLIP distance, 1.8\% L1 distance). Edge selection also
improves reliability: on the full test splits, it reduces the fraction of
outputs that fail to render by 31\% on static shaders (10.8\% to 7.5\%) and
by 48\% on dynamic shaders (8.0\% to 4.2\%), relative to GRPO without edge
selection at the same temperature. Since $T$ and $n_{\text{edges}}$ were
selected on a 900-example subset of the test split
(Section~\ref{sec:impl-details}), we note that 90\% of the examples in
Tables~\ref{tab:grpo-sweep} and \ref{tab:grpo-sweep-dynamic} were not used
for selection. An additional ablation
over LoRA rank for both the language model and vision encoder is reported
in Appendix A of the supplementary material.

\begin{table}[t]
\centering
\caption{Ablation over GRPO reward-softmax temperature $T$ and edge-selection
parameter $n_{\text{edges}}$, evaluated on the \textsc{ShadeSet} static test
split (9{,}000 examples). CLIP distance and L1 distance are computed only
over examples that rendered successfully; Compiled reports the percentage of
all 9{,}000 test examples that rendered without error. SFT (no GRPO) is
shown for reference.}
\label{tab:grpo-sweep}
\setlength{\tabcolsep}{4pt}
\begin{tabular}{lccc}
\toprule
Model & CLIP Dist $\downarrow$ & L1 Dist $\downarrow$ & Compiled (\%) $\uparrow$ \\
\midrule
SFT (no GRPO)                                       & 0.0149 & 0.0499 & 88.9 \\
\midrule
$T{=}0.005$                                         & 0.0147 & 0.0489 & 89.2 \\
$T{=}0.005,\, n_{\text{edges}}{=}1$                 & 0.0141 & 0.0485 & 89.9 \\
$T{=}0.005,\, n_{\text{edges}}{=}2$                 & 0.0146 & 0.0489 & 89.9 \\
$T{=}0.005,\, n_{\text{edges}}{=}3$                 & \textbf{0.0112} & \textbf{0.0436} & \textbf{92.5} \\
\midrule
$T{=}0.01$                                          & 0.0147 & 0.0491 & 90.2 \\
$T{=}0.01,\, n_{\text{edges}}{=}1$                  & 0.0145 & 0.0492 & 90.2 \\
$T{=}0.01,\, n_{\text{edges}}{=}2$                  & 0.0143 & 0.0481 & 89.9 \\
$T{=}0.01,\, n_{\text{edges}}{=}3$                  & 0.0143 & 0.0488 & 90.0 \\
\midrule
$T{=}0.05$                                          & 0.0142 & 0.0479 & 90.3 \\
$T{=}0.05,\, n_{\text{edges}}{=}1$                  & 0.0150 & 0.0494 & 89.6 \\
$T{=}0.05,\, n_{\text{edges}}{=}2$                  & 0.0142 & 0.0477 & 90.2 \\
$T{=}0.05,\, n_{\text{edges}}{=}3$                  & 0.0143 & 0.0484 & 89.8 \\
\bottomrule
\end{tabular}
\end{table}

\begin{table}[t]
\centering
\caption{Ablation over GRPO reward-softmax temperature $T$ and edge-selection
parameter $n_{\text{edges}}$ for the \emph{dynamic} model, evaluated on the
\textsc{ShadeSet} dynamic test split (9{,}000 examples). CLIP distance and
L1 distance are averaged over all eight frames of each animation
(Section~\ref{sec:grpo}) and computed only over examples that rendered
successfully; Compiled reports the percentage of all 9{,}000 test examples
that rendered without error. SFT (no GRPO) is shown for reference.}
\label{tab:grpo-sweep-dynamic}
\setlength{\tabcolsep}{4pt}
\begin{tabular}{lccc}
\toprule
Model & CLIP Dist $\downarrow$ & L1 Dist $\downarrow$ & Compiled (\%) $\uparrow$ \\
\midrule
SFT (no GRPO)                                       & 0.0135 & 0.0551 & 89.2 \\
\midrule
$T{=}0.005$                                         & 0.0134 & 0.0548 & 92.0 \\
$T{=}0.005,\, n_{\text{edges}}{=}1$                 & 0.0136 & 0.0555 & 91.3 \\
$T{=}0.005,\, n_{\text{edges}}{=}2$                 & 0.0134 & 0.0549 & 92.8 \\
$T{=}0.005,\, n_{\text{edges}}{=}3$                 & \textbf{0.0132} & \textbf{0.0538} & \textbf{95.8} \\
\midrule
$T{=}0.01$                                          & 0.0137 & 0.0560 & 94.3 \\
$T{=}0.01,\, n_{\text{edges}}{=}1$                  & 0.0138 & 0.0558 & 89.5 \\
$T{=}0.01,\, n_{\text{edges}}{=}2$                  & 0.0137 & 0.0559 & 93.6 \\
$T{=}0.01,\, n_{\text{edges}}{=}3$                  & 0.0134 & 0.0548 & 91.6 \\
\midrule
$T{=}0.05$                                          & 0.0134 & 0.0549 & 94.9 \\
$T{=}0.05,\, n_{\text{edges}}{=}1$                  & 0.0136 & 0.0556 & 91.1 \\
$T{=}0.05,\, n_{\text{edges}}{=}2$                  & 0.0135 & 0.0548 & 95.7 \\
$T{=}0.05,\, n_{\text{edges}}{=}3$                  & 0.0136 & 0.0555 & 93.8 \\
\bottomrule
\end{tabular}
\end{table}

\section{Conclusion}
\label{sec:conclusion}

We presented ShaderArt, a vision-language model fine-tuned with LoRA and
edge-selection GRPO to generate GLSL shader code that visually reproduces a
target input image, along with \textsc{ShadeSet}, a procedurally generated
dataset built specifically to support this task in the absence of any
existing dataset suited to it. ShaderArt substantially outperforms general-purpose VLMs such as GPT and Gemini at this task in visual fidelity to the target image. In compilation rate, it exceeds Gemini but remains slightly below GPT, which produces shaders that compile reliably yet bear little visual resemblance to the target. A key limitation of this work, however, is that \textsc{ShadeSet} is entirely synthetic: our results establish that
image-conditioned shader generation is tractable within a well-defined
procedural space, but do not yet demonstrate that this capability transfers
to the more varied, hand-authored shaders artists and developers write in
practice. We discuss this and other limitations below, along with directions
for future work.

\subsection{Limitations}
\label{sec:limitations}

\textbf{Scope of \textsc{ShadeSet}.} \textsc{ShadeSet} is synthetic and
procedurally generated by construction, and deliberately excludes three-dimensional geometry, complex lighting, and noise-based textures. We note that this scope, while narrower
than the full range of shaders found on platforms such as Shadertoy, targets
a category of shader --- simple 2D procedural gradients and compositions ---
that is increasingly common in web and product design, rather than
serving only as a simplified precursor to more elaborate 3D rendering.
Whether the same approach extends to raymarched 3D scenes, fractals, or
noise-based procedural textures remains an open question and a natural
direction for future work (Section~\ref{sec:future-work}). ShaderArt's
performance degrades somewhat as the number of shapes in a scene increases, though it remains
high even at three shapes. More importantly,
because \textsc{ShadeSet} contains no real-world or artist-authored shaders,
it remains untested whether ShaderArt's capabilities generalize beyond this
procedural space to the substantially more diverse shaders used in practice.

\textbf{CLIP as a reward and evaluation signal.} Our GRPO reward, and one of
our two evaluation metrics, rely on CLIP similarity as a proxy for
human-perceived visual correspondence. While prior work has shown CLIP
similarity to correlate well with human judgment on natural images
(Section~\ref{sec:related}), this correlation has not been specifically
validated on procedural, non-photographic imagery such as ours, and CLIP
similarity does not always align with pixel-exact reconstruction, which is
why we additionally report L1 distance.

\textbf{Render failures.} Not every generated shader compiles and renders
successfully. On both static and dynamic shaders, GPT-5.5 achieves a higher
compilation rate than ShaderArt (Tables~\ref{tab:main-results} and
\ref{tab:main-results-dynamic}), despite ShaderArt's substantially better
visual fidelity on both metrics. Among the fine-tuned ShaderArt variants,
edge selection improves compilation rate over the SFT-only and
no-edge-selection ablations in most, but not all, configurations. A
nontrivial fraction of ShaderArt's outputs still fail to render in both
settings, and our reported CLIP and L1 scores are computed only over the
successfully rendered subset, which should be kept in mind when
interpreting these numbers alongside the compilation rate itself.

\textbf{Evaluation protocol.} Stage~2 hyperparameters were selected on a
900-example subset of the test split (Section~\ref{sec:impl-details}), and
all results come from a single training run; variance across random seeds
is not reported. For dynamic shaders, generated motion is evaluated only at
the eight timestamps used in training. Because generated motion is an
analytic function of \texttt{iTime}, these frames constrain its parameters,
but they cannot rule out errors between sampled frames, such as aliased
rotation.

\subsection{Future Work}
\label{sec:future-work}

The most direct extension of this work is to move beyond \textsc{ShadeSet}
toward real-world, artist-authored shaders. This is made difficult, however,
by the absence of any existing large-scale dataset of this kind: as
discussed in Section~\ref{sec:related}, the largest available source of
real-world GLSL code, Shadertoy, frequently depends on
runtime inputs, external buffers, and time-dependent behavior that cannot be
recovered from a target image alone, making it unsuitable for direct use
without substantial curation or filtering. Constructing such a dataset,
whether by curating and adapting existing sources such as Shadertoy or by
collecting human-authored image-shader pairs directly, is therefore an
important direction for future work in its own right, and a prerequisite
for evaluating whether ShaderArt's capabilities generalize beyond the
procedural space covered by \textsc{ShadeSet}. Because our GRPO stage
requires only target images rather than ground-truth code
(Section~\ref{sec:grpo}), such data need not be paired with code, provided
its targets can be reproduced by a self-contained shader. Beyond dataset
scope, future
work could also extend \textsc{ShadeSet} itself to cover three-dimensional
geometry, lighting, and noise-based textures, explore reward signals that
complement or replace CLIP similarity, and extend edge-selection GRPO to
larger group sizes and longer training budgets than we explore here.

\bibliographystyle{eg-alpha-doi} 
\bibliography{egbibsample}       



\end{document}


\pagestyle{empty}

\onecolumn
\begin{center}
{\LARGE \bfseries ShaderArt: Image-Conditioned Shader Code Generation with Vision-Language Models \\[4pt] Supplementary Material}\\[10pt]
\end{center}
\vspace{1cm}

\section{APPENDIX A: LoRA Rank and Input Resolution Ablation}
\label{sec:appendix-ablations}
We ablate two design choices: the LoRA rank used for the language-model
and vision-encoder adapters, varying $r$
and $r_v$ independently while holding all other hyperparameters fixed at
the values used for the supervised fine-tuning stage of our main reported model; and the input image
resolution, comparing the $256\times256$ resolution at which
\textsc{ShadeSet} images are natively rendered against the
$512\times512$ resolution used by our main reported model, obtained by
bilinear upscaling. All results are
reported on the \textsc{ShadeSet} static test split (9{,}000 examples).
\begin{table}[H]
\centering
\caption{Ablation over input image resolution and LoRA rank for the
language model ($r$) and vision encoder ($r_v$), evaluated on the
\textsc{ShadeSet} static test split (9{,}000 examples). CLIP distance and
L1 distance are computed only over examples that rendered successfully;
Compiled reports the percentage of all test examples that rendered without
error.}
\label{tab:lora-rank-ablation}
\setlength{\tabcolsep}{5pt}
\begin{tabular}{cccccc}
\toprule
Image Size & $r_v$ & $r$ & CLIP Dist $\downarrow$ & L1 Dist $\downarrow$ & Compiled (\%) $\uparrow$ \\
\midrule
$256\times256$ & 16 & 16 & 0.1734 & 0.4478 & 29.1 \\
$256\times256$ & 16 & 32 & 0.0339 & 0.1002 & 46.5 \\
$256\times256$ & 16 & 64 & 0.0418 & 0.1179 & 52.1 \\
$256\times256$ & 32 & 16 & 0.1436 & 0.3234 & 17.1 \\
$256\times256$ & 32 & 32 & 0.0255 & 0.0808 & 84.5 \\
$256\times256$ & 32 & 64 & 0.0351 & 0.1044 & 84.0 \\
$256\times256$ & 64 & 16 & 0.0267 & 0.0827 & 95.0 \\
$256\times256$ & 64 & 32 & 0.0389 & 0.1137 & 78.0 \\
$256\times256$ & 64 & 64 & 0.0434 & 0.1204 & 35.5 \\
\midrule
$512\times512$ & 16 & 16 & 0.0321 & 0.0947 & 69.9 \\
$512\times512$ & 16 & 32 & 0.0256 & 0.0825 & 81.1 \\
$512\times512$ & 16 & 64 & 0.0230 & 0.0733 & 85.6 \\
$512\times512$ & 32 & 16 & 0.0220 & 0.0719 & 93.6 \\
$512\times512$ & 32 & 32 & 0.0129 & 0.0455 & 83.9 \\
$512\times512$ & 32 & 64 & 0.0135 & 0.0468 & 81.0 \\
$512\times512$ & 64 & 16 & 0.0275 & 0.0847 & 90.1 \\
$512\times512$ & 64 & 32 & 0.0149 & 0.0499 & 88.9 \\
$512\times512$ & 64 & 64 & 0.0987 & 0.1744 & 91.3 \\
\bottomrule
\end{tabular}
\end{table}
The final configuration ($r_v{=}64$, $r{=}32$, $512\times512$) was selected
by training loss (Section~4.1 of the main paper), not by this sweep; we
report the sweep on the test split for transparency only. All
configurations are evaluated after supervised fine-tuning, without GRPO, so
the selected configuration corresponds to the SFT-only row of Table~3 in
the main paper. Upscaling the input to $512\times512$ improves results for
most rank combinations, and several configurations perform comparably to
the selected one.
\newpage

\section{APPENDIX B: Dynamic Model: Prior Shader Ablation}
\label{sec:appendix-prior}
We ablate the prior-shader conditioning mechanism used by the dynamic
model, comparing the dynamic model with prior-shader conditioning against a
variant trained and evaluated using only the eight animation frames and
the fixed prompt as input, with no prior shader supplied. Both variants are
evaluated after supervised fine-tuning, without GRPO, so the ''with prior''
row corresponds to the SFT-only row of Table~4 in the main paper.
Table~\ref{tab:prior-ablation} reports results on the full
\textsc{ShadeSet} dynamic test split.

\begin{table}[H]
\centering
\caption{Ablation over prior-shader conditioning for the dynamic model,
evaluated on the \textsc{ShadeSet} dynamic test split (9{,}000 examples).
CLIP distance and L1 distance are averaged over all eight frames of each
animation and computed only over examples that rendered successfully;
Compiled reports the percentage of all test examples that rendered
without error.}
\label{tab:prior-ablation}
\setlength{\tabcolsep}{5pt}
\begin{tabular}{lccc}
\toprule
Configuration & CLIP Dist $\downarrow$ & L1 Dist $\downarrow$ & Compiled (\%) $\uparrow$ \\
\midrule
Frames + prompt only (no prior) & 0.1030 & 0.3277 & 62.0 \\
\textbf{Frames + prompt + prior shader (SFT, ours)} & \textbf{0.0135} & \textbf{0.0551} & \textbf{89.2}\\
\bottomrule
\end{tabular}
\end{table}

\begin{figure}[H]
\centering
\includegraphics[width=0.9\linewidth]{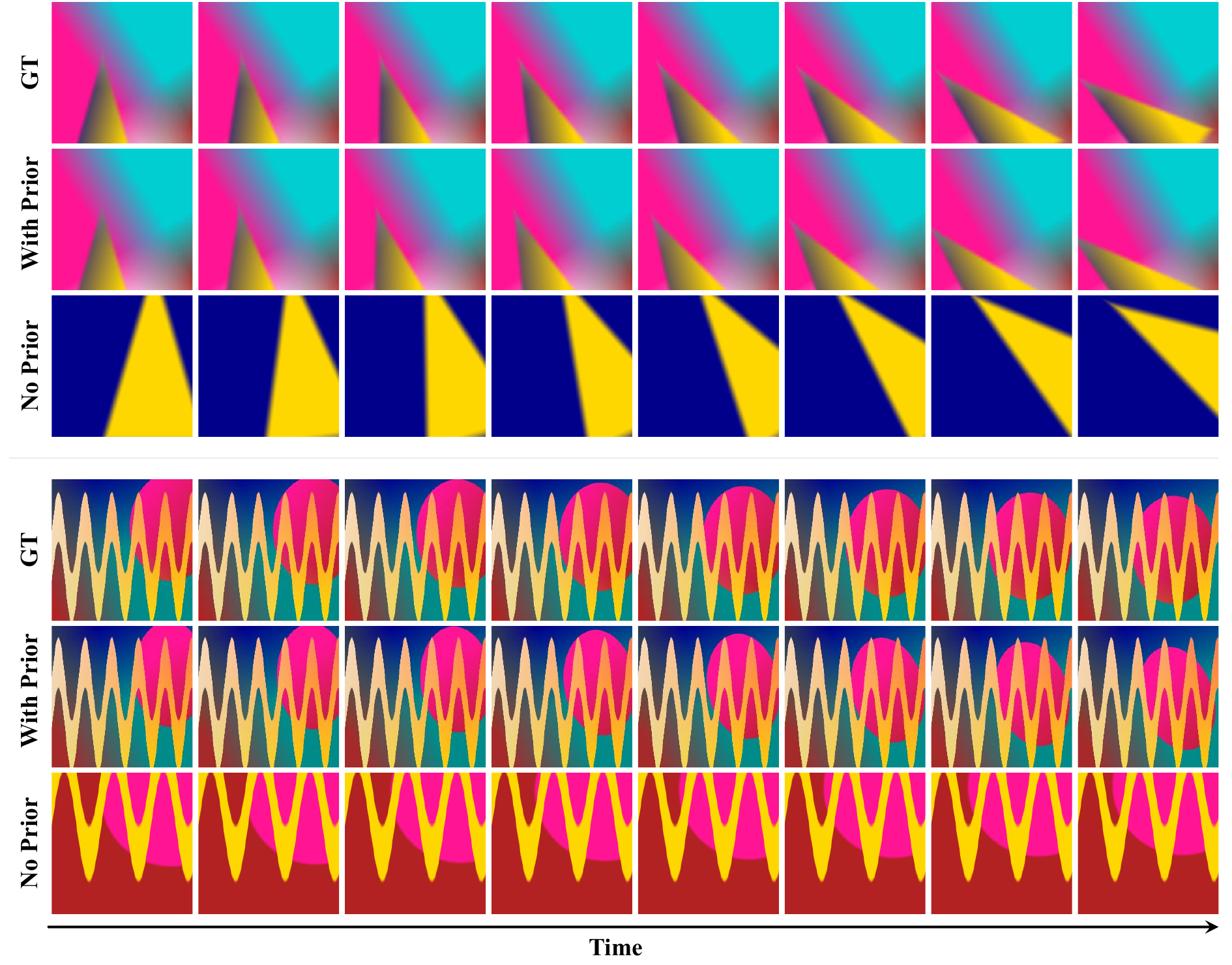}
\caption{Qualitative comparison of the dynamic model with and without
prior-shader conditioning, on two representative animated examples (top
and bottom groups), shown across eight frames sampled over time
(left to right). ``With Prior'' closely tracks the ground truth (GT) in
both shape and color across all frames. ``No Prior'' recovers the rough
motion and silhouette of the animation but consistently fails to reproduce
the correct color palette and composition detail, illustrating that the
prior shader supplies essential structural and color information not
otherwise recoverable from the eight frames alone.}
\label{fig:prior-ablation-qualitative}
\end{figure}

\clearpage
\section{APPENDIX C: Full Prompt Text}
\label{sec:appendix-prompt}

We provide the complete, fixed textual instruction supplied to ShaderArt
alongside the input image(s). The static and dynamic models use different
instructions, given below; the dynamic model's instruction is identical
regardless of whether the prior-shader ablation condition
(Appendix~\ref{sec:appendix-prior}) is used, since the two conditions differ
only in whether a prior shader is appended as additional input after this
instruction, not in the instruction text itself.

\subsection{Static Model}
\label{sec:appendix-prompt-static}

\begin{tcolorbox}[
    breakable,
    colback=black!3,
    colframe=black!40,
    title=Static model prompt,
    fonttitle=\bfseries\small,
    coltitle=black,
    colbacktitle=black!10,
    boxrule=0.5pt,
    left=6pt, right=6pt, top=4pt, bottom=4pt
]
\ttfamily\small
You are an expert ShaderToy GLSL fragment shader programmer. Your task is
to examine the rendered image and write the exact ShaderToy fragment
shader source code that produces it.\\[6pt]
Rules:\\
- Output ONLY raw GLSL code, nothing else\\
- No markdown, no code blocks, no backticks\\
- No comments of any kind (no // or /* */)\\
- No \#include or \#import directives\\
- No explanations, no preamble, no notes\\
- Start directly with the first line of GLSL code\\[6pt]
ShaderToy requirements:\\
- Main function signature must be exactly: void mainImage(out vec4
fragColor, in vec2 fragCoord)\\
- Use ShaderToy built-in uniforms only: iResolution, iTime, iTimeDelta,
iFrame, iMouse, iDate, iSampleRate\\
- Do NOT use gl\_FragCoord, gl\_FragColor, or any standard GLSL main()\\
- Do NOT use any textures or iChannel unless visible in the image\\
- GLSL version is implicit, do NOT write \#version
\end{tcolorbox}

\subsection{Dynamic Model}
\label{sec:appendix-prompt-dynamic}

\begin{tcolorbox}[
    breakable,
    colback=black!3,
    colframe=black!40,
    title=Dynamic model prompt (with prior shader),
    fonttitle=\bfseries\small,
    coltitle=black,
    colbacktitle=black!10,
    boxrule=0.5pt,
    left=6pt, right=6pt, top=4pt, bottom=4pt
]
\ttfamily\small
You are an expert ShaderToy GLSL fragment shader programmer. You are shown
an ordered sequence of frames sampled over time from a single animated
ShaderToy fragment shader. Your task is to write the exact ShaderToy
fragment shader source code that produces this animation.\\[6pt]
Rules:\\
- Output ONLY raw GLSL code, nothing else\\
- No markdown, no code blocks, no backticks\\
- No comments of any kind (no // or /* */)\\
- No \#include or \#import directives\\
- No explanations, no preamble, no notes\\
- Start directly with the first line of GLSL code\\[6pt]
ShaderToy requirements:\\
- Main function signature must be exactly: void mainImage(out vec4
fragColor, in vec2 fragCoord)\\
- Use ShaderToy built-in uniforms only: iResolution, iTime, iTimeDelta,
iFrame, iMouse, iDate, iSampleRate\\
- Do NOT use gl\_FragCoord, gl\_FragColor, or any standard GLSL main()\\
- Do NOT use any textures or iChannel unless visible in the frames\\
- GLSL version is implicit, do NOT write \#version
\end{tcolorbox}

\clearpage
\section{APPENDIX D: Full Generated Shader Code}
\label{sec:appendix-full-code}

For reference, we provide the complete, unedited GLSL source code generated
by ShaderArt for the two examples shown in the teaser figure, in full rather
than the abbreviated excerpts shown there. The code is reproduced exactly as
generated; the single comment in the static example was emitted by the model
despite the prompt's instruction not to include comments.

\subsection{Static Example}
\label{sec:appendix-code-static}

\begin{lstlisting}
vec4 directional_gradient_4color(
vec2 fragCoord,
vec4 colorA, vec4 colorB, 
vec4 colorC, vec4 colorD,
vec2 direction,           
vec2 center,              
float change_rate         
){
	vec2 dir = normalize(direction);
	vec2 perp = vec2(-dir.y, dir.x);
	float t_main = dot(fragCoord - center, dir);
	float t_perp = dot(fragCoord - center, perp);
	t_main = clamp(0.5 + t_main * change_rate, 0.0, 1.0);
	t_perp = clamp(0.5 + t_perp * change_rate, 0.0, 1.0);
	vec4 grad_main = mix(colorA, colorB, t_main);
	vec4 grad_perp = mix(colorC, colorD, t_main);
	return mix(grad_main, grad_perp, t_perp);
}
float sdf_sine_wave(vec2 fragCoord, float swing, float freqVal, float yOrigin, float thickness, float edge)
{
	float y_offset_wave = swing * sin(freqVal * fragCoord.x) + yOrigin;
	float delta = abs(fragCoord.y - y_offset_wave) - thickness * 0.5;
	return smoothstep(edge, -edge, delta);
}

float sdf_star(vec2 fragCoord, float radius, vec2 center, float edge)
{
	vec2 coord = fragCoord - center;
	float theta_val = atan(coord.y, coord.x);
	float r = length(coord);
	float n_points = 5.0;
	float star = cos(n_points * theta_val) * 0.5 + 0.5; // 0 to 1
	float r_star = mix(radius * 0.5, radius, star);
	float magnitude = r - r_star;
	return smoothstep(edge, -edge, magnitude);
}

float sdf_triangle(vec2 fragCoord, float size, vec2 center, float edge)
{
	vec2 loc = fragCoord - center;
	float tri_h = size * sqrt(3.0) / 2.0;
	loc.y += tri_h/3.0;
	float factor = sqrt(3.0);
	loc.x = abs(loc.x);
	float d = max((loc.y * 0.5 + factor * loc.x) , -loc.y) - tri_h/2.0;
	
	return smoothstep(edge, -edge, d);
}

void mainImage( out vec4 fragColor, in vec2 fragCoord )
{
	vec4 color1 = vec4(1.000, 0.549, 0.000, 1.0);
	vec4 color2 = vec4(0.498, 1.000, 0.000, 1.0);
	vec4 color3 = vec4(1.000, 0.980, 0.941, 1.0);
	vec4 color4 = vec4(1.000, 0.078, 0.576, 1.0);
	vec2 dir = vec2(-0.5, 1.0);
	float change_rate = 0.007;
	vec4 maskA = directional_gradient_4color(fragCoord, color1, color2, color3, color4, dir, vec2(192, 34), change_rate);
	color1 = vec4(0.663, 0.663, 0.663, 1.0);
	color2 = vec4(1.000, 0.894, 0.769, 1.0);
	color3 = vec4(0.663, 0.663, 0.663, 1.0);
	color4 = vec4(0.663, 0.663, 0.663, 1.0);
	dir = vec2(-1.0, -0.25);
	change_rate = 0.002;
	vec4 maskB = directional_gradient_4color(fragCoord, color1, color2, color3, color4, dir, vec2(234, 52), change_rate);
	float mask = sdf_sine_wave(fragCoord, 61.0, 0.18, 148.0, 53.0, 2.0);
	maskB = mix(maskA, maskB, mask);
	color1 = vec4(0.541, 0.169, 0.886, 1.0);
	color2 = vec4(1.000, 0.078, 0.576, 1.0);
	color3 = vec4(0.980, 0.922, 0.843, 1.0);
	color4 = vec4(0.647, 0.165, 0.165, 1.0);
	dir = vec2(0.5, 0.5);
	vec2 center = vec2(85, 149);
	change_rate = 0.009;
	vec4 maskC = directional_gradient_4color(fragCoord, color1, color2, color3, color4, dir, center, change_rate);
	mask = sdf_star(fragCoord, 27.0, vec2(104, 151), 8.0);
	maskC = mix(maskB, maskC, mask);
	color1 = vec4(0.282, 0.239, 0.545, 1.0);
	color2 = vec4(0.502, 0.502, 0.502, 1.0);
	color3 = vec4(0.000, 0.000, 0.000, 1.0);
	color4 = vec4(0.392, 0.584, 0.929, 1.0);
	dir = vec2(0.75, 0.75);
	center = vec2(67, 166);
	change_rate = 0.008;
	vec4 maskD = directional_gradient_4color(fragCoord, color1, color2, color3, color4, dir, center, change_rate);
	mask = sdf_triangle(fragCoord, 121.0, vec2(31, 119), 6.0);
	fragColor = mix(maskC, maskD, mask);
}
\end{lstlisting}

\clearpage
\subsection{Dynamic Example}
\label{sec:appendix-code-dynamic}

\begin{lstlisting}
vec4 directional_gradient(vec2 fragCoord, vec4 colorA, vec4 colorB, vec2 direction, vec2 center, float change_rate)
{
	vec2 dir = normalize(direction);
	float t = dot(fragCoord - center, dir);
	t = 0.5 + t * change_rate;
	t = clamp(t, 0.0, 1.0);
	return mix(colorA, colorB, t);
}
vec4 directional_gradient_4color(
vec2 fragCoord,
vec4 colorA, vec4 colorB, 
vec4 colorC, vec4 colorD,
vec2 direction,           
vec2 center,              
float change_rate         
){
	vec2 dir = normalize(direction);
	vec2 perp = vec2(-dir.y, dir.x);
	float t_main = dot(fragCoord - center, dir);
	float t_perp = dot(fragCoord - center, perp);
	t_main = clamp(0.5 + t_main * change_rate, 0.0, 1.0);
	t_perp = clamp(0.5 + t_perp * change_rate, 0.0, 1.0);
	vec4 grad_main = mix(colorA, colorB, t_main);
	vec4 grad_perp = mix(colorC, colorD, t_main);
	return mix(grad_main, grad_perp, t_perp);
}
vec2 moveShape(vec2 uv, float seed, float speed)
{
	float angle = fract(seed * 127.1) * 6.28318;
	vec2 dir = vec2(cos(angle), sin(angle));
	return uv + dir * iTime * speed;
}
vec2 selfRotate(vec2 uv, vec2 shape_center, float speed)
{
	float a = iTime * speed;
	mat2 r = mat2(cos(a), -sin(a), sin(a), cos(a));
	return r * (uv - shape_center) + shape_center;
}
float rectangle_mask(vec2 fragCoord, vec2 size, vec2 center, float edge)
{
	vec2 devi = abs(fragCoord - center);
	vec2 hSize = size * 0.5;
	float sepDist = max(devi.x - hSize.x, devi.y - hSize.y);
	return smoothstep(edge, -edge, sepDist);
}

float rounded_rect_mask(vec2 fragCoord, vec2 size, vec2 center, float radius, float edge)
{
	vec2 d = abs(fragCoord - center) - size * 0.5;
	float beyond = length(max(d, 0.0)) - radius;
	float interior = min(max(d.x, d.y), 0.0);
	float distance = beyond + interior;
	return smoothstep(edge, -edge, distance);
}

float ellipse_mask(vec2 fragCoord, vec2 r_vec, vec2 center, float edge)
{
	vec2 uVec = (fragCoord - center) / r_vec;
	float len = length(uVec);
	return smoothstep(1.0 + edge, 1.0 - edge, len);
}

void mainImage( out vec4 fragColor, in vec2 fragCoord )
{
	vec4 color1 = vec4(0.855, 0.647, 0.125, 1.0);
	vec4 color2 = vec4(1.000, 0.973, 0.863, 1.0);
	vec2 center = vec2(121, 24);
	vec4 clr = directional_gradient(fragCoord, color1, color2,  vec2(-1.25, -0.25), center, 0.005);
	vec2 midPoint = vec2(223, 157);
	vec2 twirlCoord = selfRotate(fragCoord, midPoint, 1.26);
	vec2 movedCoord = moveShape(twirlCoord, 35.24, 39.7);
	color1 = vec4(1.000, 0.973, 0.863, 1.0);
	color2 = vec4(0.663, 0.663, 0.663, 1.0);
	vec4 color3 = vec4(0.502, 0.502, 0.502, 1.0);
	vec4 color4 = vec4(0.855, 0.647, 0.125, 1.0);
	center = vec2(20, 27);
	float change_rate = 0.003;
	vec4 tmp = directional_gradient_4color(movedCoord, color1, color2, color3, color4, vec2(-0.75, -1.5), center, change_rate);
	float mask = ellipse_mask(movedCoord, vec2(32, 61), midPoint, 0.05);
	tmp = mix(clr, tmp, mask);
	movedCoord = moveShape(fragCoord, 1.33, 67.0);
	color1 = vec4(1.000, 0.000, 1.000, 1.0);
	color2 = vec4(0.412, 0.412, 0.412, 1.0);
	color3 = vec4(0.871, 0.722, 0.529, 1.0);
	color4 = vec4(0.000, 1.000, 1.000, 1.0);
	center = vec2(27, 147);
	change_rate = 0.003;
	vec4 shade = directional_gradient_4color(movedCoord, color1, color2, color3, color4, vec2(1.25, 0.0), center, change_rate);
	mask = rectangle_mask(movedCoord, vec2(35, 104), vec2(175, 133), 10.0);
	shade = mix(tmp, shade, mask);
	midPoint = vec2(81, 138);
	twirlCoord = selfRotate(fragCoord, midPoint, 1.38);
	color1 = vec4(0.824, 0.412, 0.118, 1.0);
	color2 = vec4(1.000, 0.078, 0.576, 1.0);
	color3 = vec4(1.000, 0.843, 0.000, 1.0);
	color4 = vec4(1.000, 0.980, 0.941, 1.0);
	vec2 dir = vec2(1.5, -0.75);
	center = vec2(215, 54);
	change_rate = 0.006;
	vec4 s = directional_gradient_4color(twirlCoord, color1, color2, color3, color4, dir, center, change_rate);
	mask = rounded_rect_mask(twirlCoord, vec2(113, 25), midPoint, 9.0, 1.0);
	fragColor = mix(shade, s, mask);
}
\end{lstlisting}